\documentclass[10pt]{article}
\usepackage{sjtu_preprint}

\usepackage{amsmath,amssymb,bm}
\usepackage{algorithm}
\usepackage{algpseudocode}

\newcommand{\ours}{Dropout Forcing}
\newcommand{\E}{\mathbb{E}}

\setleftlogo[8.8mm]{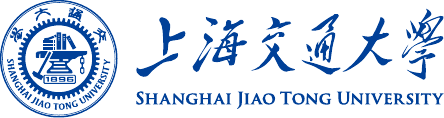}
\setrightlogo[5.6mm]{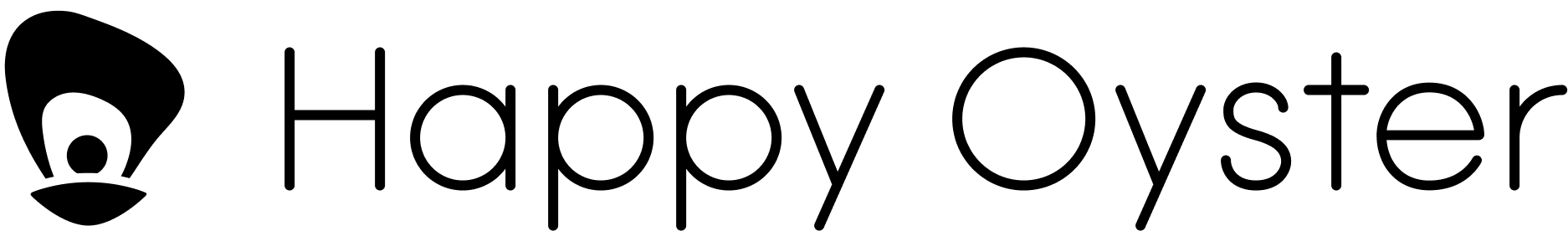}

\title{Dropout Forcing: Unbiased Historical Regularization \\ for Minute-Scale Video Generation}

\author{%
  \textbf{Zanwei Zhou}\textsuperscript{1,*},
  \textbf{Yizhen Zhang}\textsuperscript{2,*},
  \textbf{Xijun Wang}\textsuperscript{2},
  \textbf{Xiaobo Shu}\textsuperscript{2},
  \textbf{Ziheng Chen}\textsuperscript{2},\\[2pt]
  \textbf{Yuchi Xu}\textsuperscript{2},
  \textbf{Wenbo Su}\textsuperscript{2},
  \textbf{Wei Shen}\textsuperscript{1,$\dagger$},
  \textbf{Bo Zheng}\textsuperscript{2}%
}

\affiliations{%
  \textsuperscript{1}Shanghai Jiao Tong University \quad \textsuperscript{2}Alibaba ATH%
}

\contributions{%
  \textsuperscript{*}Equal contribution \quad \textsuperscript{$\dagger$}Corresponding Author%
}

\paperlinks{%
  \textcolor{black}{\faEnvelope[regular]}\enspace\href{mailto:SJTU19zzw@sjtu.edu.cn}{\textcolor{black}{\nolinkurl{SJTU19zzw@sjtu.edu.cn}}}\\[3pt]
  \textcolor{black}{\faGithub}\enspace\url{https://github.com/Zanue/Dropout-Forcing}%
}

\paperteaser{%
  \includegraphics[width=0.90\linewidth]{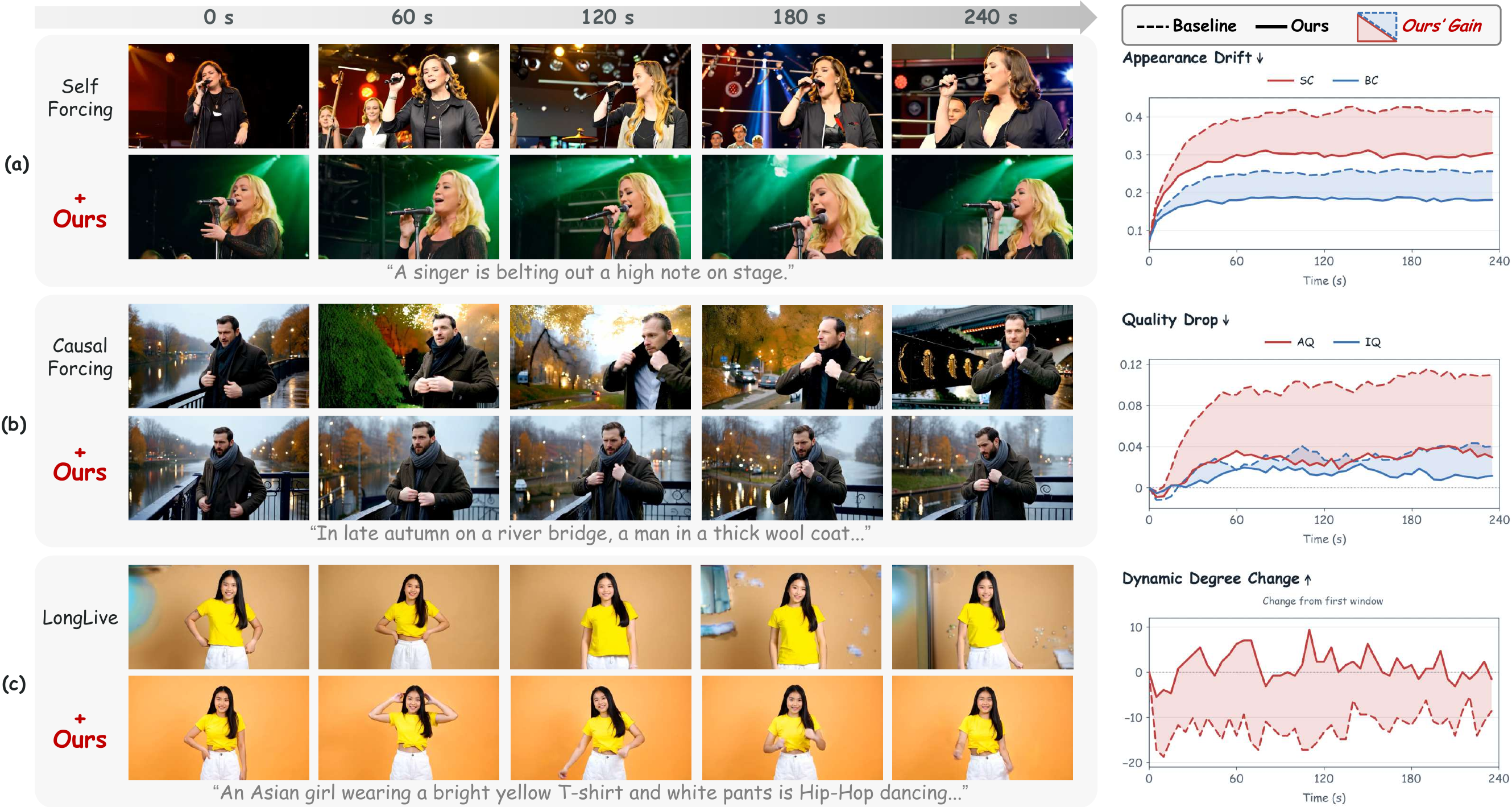}%
  \captionof{figure}{\textbf{\ours{} mitigates appearance drift and quality degradation while sustaining motion in 240s videos.} Left: sampled frames at 60s intervals from 0s to 240s for each baseline and its \ours{} counterpart. Right: temporal metrics averaged across 128 prompts. (a) Self Forcing: subject (SC) and background (BC) appearance drift; (b) Causal Forcing: aesthetic (AQ) and imaging (IQ) quality drop; (c) LongLive: dynamic degree change relative to the first 5s window. Lower drift and quality drop indicate better preservation, whereas dynamic degree changes near zero indicate sustained motion. Dashed and solid lines denote the baselines and \ours{}, respectively, with shaded areas highlighting the consistent gains of \ours{} across the 240s rollout.}%
  \label{fig:intro-teaser}%
}

\paperabstract{Autoregressive video generators rely on previously generated frames to maintain temporal continuity, yet this cached history also propagates generation errors into future predictions. To prevent models from over-relying on imperfect history, we introduce \textbf{\ours{}}, a simple historical regularization method for long-horizon video generation. Directly dropping a fixed subset of historical key-value (KV) tokens during training fails in practice: keeping the mask fixed across denoising steps permanently excludes the same historical tokens, while removing keys alters the softmax denominator and biases attention weights. To overcome both issues, \ours{} resamples random masks at each denoising step and replaces KV dropping with \emph{unbiased historical value dropout}. It keeps all keys intact in the softmax to preserve original attention weights while applying standard inverted dropout exclusively to historical values, thereby preserving the expected attention output. Furthermore, we find that a model trained this way becomes naturally robust to incomplete history, allowing us to directly drop historical KV tokens at inference to both accelerate generation and further boost performance. Across Self Forcing, Causal Forcing, and LongLive, \ours{} consistently improves visual quality, motion dynamics, and temporal stability at 60- and 240-second horizons, while reducing per-chunk inference latency by 11.1\%.}

\begin{document}

\maketitle
\clearpage

\section{Introduction}
\label{sec:intro}

% Role: opening. Long-video generation depends on self-generated history.
Autoregressive video diffusion generates long videos one chunk at a
time. Few-step causal models make this process practical
\citep{yin2025causvid}, and recent advances in self-rollout training
and streaming tuning have further extended generation length
\citep{huang2025selfforcing,yang2025longlive}.
Throughout generation, a key-value (KV) cache carries subject
appearance, scene layout, and motion into each new chunk, requiring
the model to repeatedly condition on its own previously generated outputs.

% Role: challenge. The same cache can preserve useful content and carry errors.
However, this cached history is a double-edged sword: it preserves
essential context, but it also carries generation errors forward.
Because cached representations come from imperfect model outputs rather
than clean observations, attending to them repeatedly can lock in and
amplify artifacts. Recent methods mitigate this issue by
training on self-generated histories \citep{huang2025selfforcing},
improving autoregressive initialization \citep{zhu2026causalforcing},
or tuning directly for streaming generation \citep{yang2025longlive}.
Yet in minute-scale rollouts, subject distortion, texture degradation,
and motion collapse still accumulate (Fig.~\ref{fig:intro-teaser}).
This points to a question: \textit{even after a generator
is trained on its own outputs, how can we regularize its use of history
so it does not over-rely on imperfect past predictions?}

% Role: naive dropout attempt and why it fails.
A natural idea is to apply dropout \citep{srivastava2014dropout} to the historical cache during training to regularize historical conditioning and prevent the generator from overfitting to imperfect past representations.
However, a naive implementation, directly dropping a fixed subset of
historical KV tokens, fails to improve generation and instead degrades
both visual quality and motion dynamics. Two issues cause this failure.
First, holding a dropout mask fixed across denoising steps completely
excludes a subset of history throughout the entire denoising trajectory.
Second, removing historical keys shrinks the softmax denominator and
artificially inflates the attention weights of all surviving tokens,
including those in the current chunk, biasing the attention output.

% Role: our training improvements (per-step + unbiased value dropout) and one-sentence inference finding.
To overcome both limitations, we propose \textbf{\ours{}}. During training, \ours{} resamples random masks at each
denoising step, varying which historical features are visible along the
denoising trajectory so that a token dropped at one step can still
contribute at the next. Crucially, to regularize history without biasing the attention output,
\ours{} replaces naive KV dropping with \emph{unbiased historical value
dropout}. Because attention is nonlinear in the keys but linear in the
values, \ours{} keeps all keys intact in the softmax to preserve the
original attention weights, and applies standard inverted dropout exclusively to the historical
values, which is random
zeroing paired with $1/p$ rescaling. For any fixed attention input, this injects step-wise
regularization noise while preserving the exact expected attention
output. Furthermore, we find that a model
trained this way is much more stable under incomplete history, allowing
us to directly drop a subset of historical KV tokens at inference to
both accelerate generation and further improve performance. Across Self
Forcing, Causal Forcing, and LongLive, \ours{} consistently enhances
visual quality, motion dynamics, and temporal stability at both 60s and 240s horizons.

% Role: contributions. Summarize the method, analysis, and empirical evidence.
In summary, our contributions are threefold:
\begin{itemize}
 \item \textbf{Unbiased history dropout for training.} We identify why
 naive KV dropping fails during training and propose \ours{}, which
 resamples masks across denoising steps and applies inverted dropout
 only to historical values, without biasing attention weights or altering the model architecture or training objective.
 \item \textbf{KV dropping at inference.} We show that training with
 \ours{} makes generators naturally robust to partial history, enabling
 direct historical KV dropping at inference to both shorten attention
 reads and further improve long-horizon generation quality.
 \item \textbf{Consistent minute-scale gains.} Across Self Forcing,
 Causal Forcing, and LongLive, \ours{} improves visual quality, motion
 dynamics, and temporal stability at both 60s and 240s horizons while cutting steady-state per-chunk inference latency by 11.1\%.
\end{itemize}

\section{Related Work}
\label{sec:related}

% Role: video generation and rollout-training context.
\paragraph{Long-video generation and training.}
Video diffusion models \citep{ho2022videodiffusion,ho2022imagen,blattmann2023videoldm,yang2025cogvideox}
have been extended to longer horizons through noise rescheduling and temporal attention
\citep{qiu2024freenoise,lu2024freelong}, memory mechanisms \citep{henschel2025streamingt2v},
sliding denoising windows \citep{ruhe2024rolling,kim2024fifo}, and
frame-dependent noise schedules \citep{sun2025ardiffusion,chen2025skyreelsv2,sand2025magi}.
Building on progressive and distribution-matching distillation
\citep{salimans2022progressive,yin2024dmd,yin2024dmd2}, CausVid enables
efficient few-step causal generation \citep{yin2025causvid}.
To address train--test mismatch in autoregressive generation
\citep{bengio2015scheduled,lamb2016professor}, Self Forcing trains directly on
self-generated rollouts \citep{huang2025selfforcing}, Causal Forcing refines
teacher-based ODE initialization \citep{zhu2026causalforcing}, and
LongLive introduces streaming long-horizon tuning \citep{yang2025longlive}.
More recently, Context Forcing leverages a long-context teacher \citep{chen2026contextforcing},
while Self Gradient Forcing backpropagates future supervision through
recomputed history \citep{zhuang2026sgf}.
\ours{} is orthogonal to these paradigms: it regularizes how the generator attends to cached history without altering the model architecture or training objective.

% Role: dropout and attention-level regularization.
\paragraph{Dropout and attention regularization.}
Dropout is a classic regularizer for neural networks and Transformers
\citep{srivastava2014dropout,vaswani2017attention}, with variational extensions sharing masks across time steps in recurrent models \citep{gal2016variational} and spatial blocks in convolutional networks \citep{ghiasi2018dropblock}.
Inside attention layers, DropAttention masks and renormalizes post-softmax weights
\citep{lin2019dropattention}, whereas DropKey masks keys prior to the softmax
\citep{li2023dropkey}.
When applied only to historical tokens in autoregressive generation, however, both strategies alter the softmax normalization across history and current-chunk tokens, shifting attention mass and biasing the output.
Instead, \ours{} resamples history masks across denoising steps and applies standard inverted dropout exclusively to historical values while keeping all keys intact in the softmax, preserving the expected attention output during training and enabling direct KV dropping at inference.

% Role: history conditioning in long-video generation.
\paragraph{History conditioning in long-video generation.}
How a generator conditions on past frames is central to long-horizon stability.
To reduce reliance on clean context, Diffusion Forcing varies per-token noise levels \citep{chen2024diffusionforcing}, History-Guided Video Diffusion explores guidance across variable history lengths \citep{song2025historyguided}, In-Context Forcing progressively noises historical latents \citep{yang2026incontext}, and Stable Video Infinity recycles generated errors during training \citep{li2026stablevideoinfinity}.
Other works structure or compress historical context by temporal scale and frame importance \citep{jin2025pyramidflow,zhang2025framepack} or allocate KV cache budgets across attention heads \citep{chen2026pyramidforcing}.
Unlike approaches that re-noise context latents, require auxiliary reconstruction losses \citep{he2022mae,tong2022videomae}, or permanently evict cached tokens, \ours{} regularizes historical conditioning directly through unbiased value dropout in training and lightweight historical KV dropping at inference.
Resampling lets a historical value masked at one step contribute at the next. The model learns from different views of the same history.

\section{Method}
\label{sec:method}

\begin{figure}[!t]
 \centering
 \includegraphics[width=0.86\linewidth]{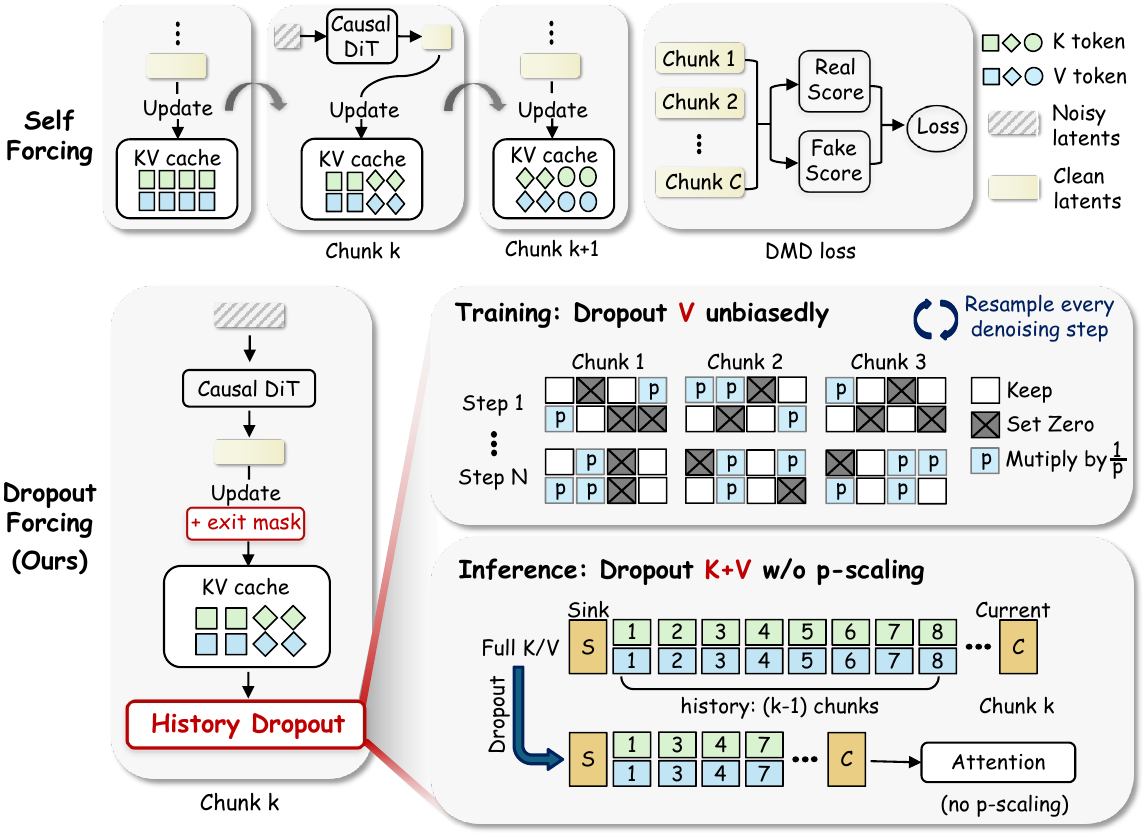}
 \caption{\textbf{Overview of \ours{}.}
 \textbf{Training:} History masks are resampled at each denoising step. To regularize historical conditioning without biasing attention weights, all keys are retained in the softmax while standard inverted dropout (random zeroing with $1/p$ rescaling) is applied exclusively to historical values, preserving the expected attention output. Cache refresh reuses the exit-step mask.
 \textbf{Inference:} Historical KV tokens are resampled and directly dropped per attention call while always keeping sink (S) and current-chunk (C) tokens, accelerating attention without value rescaling or modifying the stored cache.}
 \label{fig:method}
\end{figure}

\subsection{Preliminaries}
% Role: setting and notation. Separate dropout-eligible history from always-retained tokens.
Let $x_{1:B}$ denote a video partitioned into $B$ latent chunks and $c$ its
text condition. At denoising step $s\in\{1,\ldots,S\}$, the generator
predicts chunk $b$ from its noisy latents conditioned on a KV cache of preceding
chunks. Let $H_b$ denote the set of historical token indices eligible for dropout under the cache policy, and let $C_b$ denote all remaining
self-attention token indices, which include the
current chunk and, at inference, any protected attention-sink tokens.
For a query $q_i$ and key-value pairs $(k_j, v_j)$ with head dimension $d$, standard full-cache self-attention computes
\begin{equation}
 \ell_{ij}=\frac{q_i^\top k_j}{\sqrt{d}},\qquad
 a_i=\frac{\sum_{j\in H_b\cup C_b}e^{\ell_{ij}}v_j}
 {\sum_{j\in H_b\cup C_b}e^{\ell_{ij}}}.
 \label{eq:dense}
\end{equation}
To separate the role of history from the current chunk, we can write the full-cache softmax weights $\alpha_{ij}$ and the historical attention contribution $h_i$ as
\begin{equation}
 \alpha_{ij}=\frac{e^{\ell_{ij}}}{Z_i},\qquad
 Z_i=\sum_{k\in H_b\cup C_b}e^{\ell_{ik}},\quad
 h_i=\sum_{j\in H_b}\alpha_{ij}v_j,
 \label{eq:attention-weights}
\end{equation}
so that $a_i = h_i + \sum_{j\in C_b}\alpha_{ij}v_j$. For brevity, layer, head, and step indices are omitted when clear from context. Tokens in $C_b$ are kept, and text cross-attention is unchanged.

\subsection{Naive History Dropout and Its Limitations}
\label{sec:naive-dropout}
% Role: how naive dropout is implemented and the two reasons it fails.
To prevent the generator from over-relying on imperfect cached history during self-rollout training, a straightforward idea is to randomly drop a subset of historical KV tokens. Specifically, for each historical token $j\in H_b$, a naive implementation samples a binary retention mask
\begin{equation}
 m_j\sim\operatorname{Bernoulli}(p),\qquad
 p=1-r,\qquad 0\le r<1,
 \label{eq:probability}
\end{equation}
where $r$ is the dropout rate and $p$ is the retention probability, holds this mask fixed across all $S$ denoising steps, and directly removes the masked KV pairs from attention:
\begin{equation}
 a_i^{\mathrm{drop}}=
 \frac{\sum_{j\in H_b}m_je^{\ell_{ij}}v_j+
       \sum_{j\in C_b}e^{\ell_{ij}}v_j}
      {\sum_{j\in H_b}m_je^{\ell_{ij}}+
       \sum_{j\in C_b}e^{\ell_{ij}}}.
 \label{eq:direct-drop}
\end{equation}
In practice, this naive approach degrades both visual quality, motion dynamics, and temporal stability (Table~\ref{tab:component-results}) due to two fundamental issues:
\begin{enumerate}
 \item \textbf{Persistent feature exclusion across denoising steps.} Holding $m_j$ fixed across all $S$ denoising steps completely hides the dropped $(1-p)$ fraction of history throughout the entire denoising trajectory, while leaving the surviving $p$ fraction continuously visible. The model thus loses access to context in dropped tokens while still overfitting to artifacts in the surviving ones.
 \item \textbf{Biased attention normalization.} Because the softmax operation is nonlinear in the keys, removing historical keys shrinks the denominator from $Z_i$ to $Z_i(M) = \sum_{j\in H_b}m_je^{\ell_{ij}} + \sum_{j\in C_b}e^{\ell_{ij}} < Z_i$. This artificially inflates the attention weight of every surviving token from $\alpha_{ij}$ to $\alpha_{ij}Z_i/Z_i(M)$---including tokens in the current chunk $C_b$, which are never dropped. Consequently, attention mass is systematically shifted away from history and toward $C_b$, making $a_i^{\mathrm{drop}}$ a biased estimator of $a_i$ even for fixed $(Q,K,V)$ (see Appendix~\ref{app:renormalization}).
\end{enumerate}

\subsection{Step-Dependent History Masks}
\label{sec:step-masks}
% Role: first improvement—vary masks across denoising steps.
To overcome the first limitation, \ours{} resamples historical masks independently at each denoising step $s\in\{1,\ldots,S\}$, drawing $m_j^{(s)}\sim\operatorname{Bernoulli}(p)$ for each $j\in H_b$.
Varying the mask along the denoising trajectory exposes the generator to different partial views of the historical cache: a token dropped at one step can still contribute at the next.
Across $S$ denoising steps, both a fixed mask and step-dependent masks retain each historical token for $Sp$ steps in expectation, preserving the overall context budget. However, the probability that any historical token remains continuously visible across all $S$ steps drops from $p$ under a fixed mask to $p^S$ under step-dependent masks, preventing the generator from relying on any single historical feature.

At a given step $s$, the mask for a historical KV chunk is shared across layers and attention heads (which avoids per-head indexing overhead during training) and reused when generating subsequent chunks at step $s$.
When encoding a newly generated chunk into the KV cache, the context-refresh forward pass reuses that chunk's exit-step mask from its final denoising step.

\subsection{Unbiased Historical Value Dropout}
\label{sec:history-estimator}
% Role: second improvement—keep full keys in softmax and apply inverted dropout to historical values.
To overcome the second limitation and regularize history without distorting attention weights, \ours{} replaces direct KV removal with \emph{unbiased historical value dropout}.
Our key observation is that while attention is nonlinear in the keys, it is \emph{linear} in the values once the softmax weights $\alpha_{ij}$ are fixed.
We therefore keep all keys intact in the softmax computation---preserving the full denominator $Z_i$ and original attention weights $\alpha_{ij}$---and apply standard inverted dropout exclusively to the historical values.
Specifically, with $m_j = m_j^{(s)}$, we zero out masked historical values and rescale the surviving ones by $1/p$:
\begin{align}
 \widehat h_i&=\sum_{j\in H_b}\frac{m_j}{p}\alpha_{ij}v_j,
 \label{eq:history-estimator}\\
 \widehat a_i&=\widehat h_i+\sum_{j\in C_b}\alpha_{ij}v_j,
 \label{eq:unbiased}
\end{align}
where the contribution from $C_b$ is left untouched.
Equivalently, historical values receive effective weights
$\widehat\alpha_{ij}=(m_j/p)\alpha_{ij}$ without post-masking renormalization.

% Role: guarantee. Explain why inverse-probability scaling preserves the mean.
For any fixed input $(Q,K,V)$, both $\alpha_{ij}$ and $v_j$ remain constant with respect to the mask, and $\E_M[m_j/p\mid Q,K,V]=1$. By linearity of expectation, our training operator is locally unbiased:
\begin{equation}
 \E_M[\widehat h_i\mid Q,K,V]
 =h_i,\qquad
 \E_M[\widehat a_i\mid Q,K,V]=a_i.
 \label{eq:attention-expectation}
\end{equation}
Equation~\eqref{eq:attention-expectation} holds locally at each attention call, injecting zero-mean regularization noise into historical conditioning without biasing the immediate attention update. Note that value dropout modifies only the temporary value tensor inside the attention operation, leaving the stored KV cache, positional encodings, and text cross-attention unchanged. For each sampled mask, attention remains differentiable.

\paragraph{Integration with self-rollout training.}
\ours{} plugs directly into existing self-rollout training frameworks such as Self Forcing \citep{huang2025selfforcing} without modifying the training objective.
Let $G_\theta(z,c;M)$ denote the video sequence generated from noise $z$,
text condition $c$, and step-indexed masks $M=\{M^{(s)}\}_{s=1}^{S}$.
We optimize the generator using the standard distribution-matching distillation (DMD) loss on these masked rollouts:
\begin{equation}
 \mathcal{L}(\theta)=
 \E_{c,z,M}\!\left[
 \mathcal{L}_{\mathrm{DMD}}\bigl(G_\theta(z,c;M);c\bigr)\right],
 \label{eq:objective}
\end{equation}
while updating the fake-score network on samples from the same masked rollout process, introducing no extra parameters or auxiliary losses.

\subsection{Historical KV Dropping at Inference}
\label{sec:inference}
% Role: motivation and KV dropping at inference. Shorten history reads while keeping stable anchors.
While unbiased value dropout is essential for stable training, keeping all keys in the softmax does not reduce the number of tokens processed by attention. However, because a generator trained with \ours{} learns to synthesize coherent frames from incomplete history, we find that at inference we can directly drop historical KV pairs before attention---both to accelerate generation and to further curb long-horizon error accumulation.

Specifically, during inference, we retain a random subset $R_b \subseteq H_b$ of non-sink historical tokens with keep ratio $\rho\in(0,1]$, while always keeping the protected sink and current-chunk tokens $C_b$. This yields the active index set
\begin{equation}
 I_{b}=R_{b}\cup C_b.
 \label{eq:inference-set}
\end{equation}
We gather both keys and values at $I_b$ and compute standard attention without value rescaling:
\begin{equation}
 a^{\mathrm{inf}}_{i}=
 \frac{\sum_{j\in I_{b}}\exp(\ell_{ij})v_{j}}
      {\sum_{j\in I_{b}}\exp(\ell_{ij})}.
 \label{eq:inference-attention}
\end{equation}
Unlike cache eviction methods, this KV dropping only filters what is read during attention while leaving the full KV cache intact in memory. As shown in Table~\ref{tab:component-results}, pairing \ours{} training with historical KV dropping at inference improves visual quality and motion dynamics over full-history inference while shortening the context length.

\section{Experiments}
\label{sec:experiments}

% Role: opening. Keep the evaluation scope visible and defer protocol details.
We evaluate \ours{} on 60s and 240s video generation across three Wan-based autoregressive backbones \citep{wan2025wan}: Self Forcing \citep{huang2025selfforcing},
Causal Forcing \citep{zhu2026causalforcing}, and LongLive \citep{yang2025longlive}.
Following Self Gradient Forcing \citep{zhuang2026sgf}, we evaluate 60s rollouts on VBench-Long prompts and 240s rollouts on MovieGen prompts using VBench metrics \citep{huang2023vbench}: aesthetic quality (AQ), background consistency (BC), dynamic degree (DD), imaging quality (IQ), motion smoothness (MS), subject consistency (SC), and temporal flickering (TF). Full experimental settings are provided in Appendix~\ref{app:implementation}.

\begin{table}[t]
 \centering
 \renewcommand{\arraystretch}{1.12}
 \caption{Main quantitative comparison at 60s and 240s across Self Forcing,
 Causal Forcing, and LongLive. Lat. denotes steady-state latency per chunk on a single NVIDIA H20 GPU with a populated history cache (see Appendix~\ref{app:latency}).}
 \label{tab:main}
 \vspace{4pt}
 \small
 \setlength{\tabcolsep}{2pt}
 \begin{tabular*}{\linewidth}{@{\extracolsep{\fill}}clrrrrrrrc@{}}
  \toprule
  Horizon & Method & AQ$\uparrow$ & BC$\uparrow$ & DD$\uparrow$ & IQ$\uparrow$ & MS$\uparrow$ & SC$\uparrow$ & TF$\uparrow$ & Lat. (s)$\downarrow$ \\
  \midrule
  \multirow{6}{*}{60s} & Self Forcing & 0.582 & \textbf{0.953} & 0.693 & 0.703 & \textbf{0.979} & 0.965 & 0.981 & 0.72 \\
   & Self Forcing + Ours & \textbf{0.595} & \textbf{0.953} & \textbf{0.785} & \textbf{0.708} & \textbf{0.979} & \textbf{0.966} & \textbf{0.985} & \textbf{0.64} \\
  \cmidrule(l){2-10}
   & Causal Forcing & 0.562 & 0.958 & 0.451 & 0.702 & \textbf{0.986} & 0.964 & \textbf{0.982} & 0.72 \\
   & Causal Forcing + Ours & \textbf{0.604} & \textbf{0.960} & \textbf{0.565} & \textbf{0.710} & \textbf{0.986} & \textbf{0.972} & \textbf{0.982} & \textbf{0.64} \\
  \cmidrule(l){2-10}
   & LongLive & 0.573 & 0.951 & 0.709 & 0.694 & 0.975 & 0.960 & \textbf{0.982} & 0.72 \\
   & LongLive + Ours & \textbf{0.612} & \textbf{0.966} & \textbf{0.765} & \textbf{0.706} & \textbf{0.980} & \textbf{0.977} & \textbf{0.982} & \textbf{0.64} \\
  \midrule
  \multirow{6}{*}{240s} & Self Forcing & 0.548 & 0.956 & 0.713 & 0.694 & \textbf{0.979} & 0.959 & 0.971 & 0.72 \\
   & Self Forcing + Ours & \textbf{0.560} & \textbf{0.959} & \textbf{0.790} & \textbf{0.714} & \textbf{0.979} & \textbf{0.965} & \textbf{0.979} & \textbf{0.64} \\
  \cmidrule(l){2-10}
   & Causal Forcing & 0.503 & 0.956 & 0.536 & 0.688 & \textbf{0.983} & 0.957 & 0.976 & 0.72 \\
   & Causal Forcing + Ours & \textbf{0.565} & \textbf{0.962} & \textbf{0.645} & \textbf{0.704} & \textbf{0.983} & \textbf{0.969} & \textbf{0.981} & \textbf{0.64} \\
  \cmidrule(l){2-10}
   & LongLive & 0.540 & 0.955 & 0.783 & 0.682 & 0.972 & 0.954 & 0.976 & 0.72 \\
   & LongLive + Ours & \textbf{0.574} & \textbf{0.965} & \textbf{0.873} & \textbf{0.697} & \textbf{0.979} & \textbf{0.972} & \textbf{0.982} & \textbf{0.64} \\
  \bottomrule
 \end{tabular*}
\end{table}

\subsection{Long-Horizon Generation Quality}
% Role: evidence. Establish the full method's joint quality and motion gains.
As shown in Table~\ref{tab:main}, \ours{} consistently improves
aesthetic quality (AQ), imaging quality (IQ), and dynamic degree (DD) across all three backbones at both 60s and 240s, while matching or improving the consistency and smoothness metrics (BC, SC, MS, and TF).
Considering visual quality and motion together is essential for long-horizon evaluation: a generator can artificially inflate consistency scores by producing nearly static frames, whereas \ours{} achieves higher visual fidelity and stability alongside substantially stronger motion.
For instance, at 240s, \ours{} boosts Causal Forcing's AQ from 0.503 to 0.565 and DD from 0.536 to 0.645; on LongLive, DD increases from 0.783 to 0.873 while AQ rises from 0.540 to 0.574 and IQ from 0.682 to 0.697.
Self Forcing shows the same pattern, with DD rising from 0.693 to 0.785 at 60s and from 0.713 to 0.790 at 240s alongside consistent gains in both AQ and IQ.

\begin{figure}[!tbp]
 \centering
 \includegraphics[width=\linewidth,height=0.88\textheight,keepaspectratio]{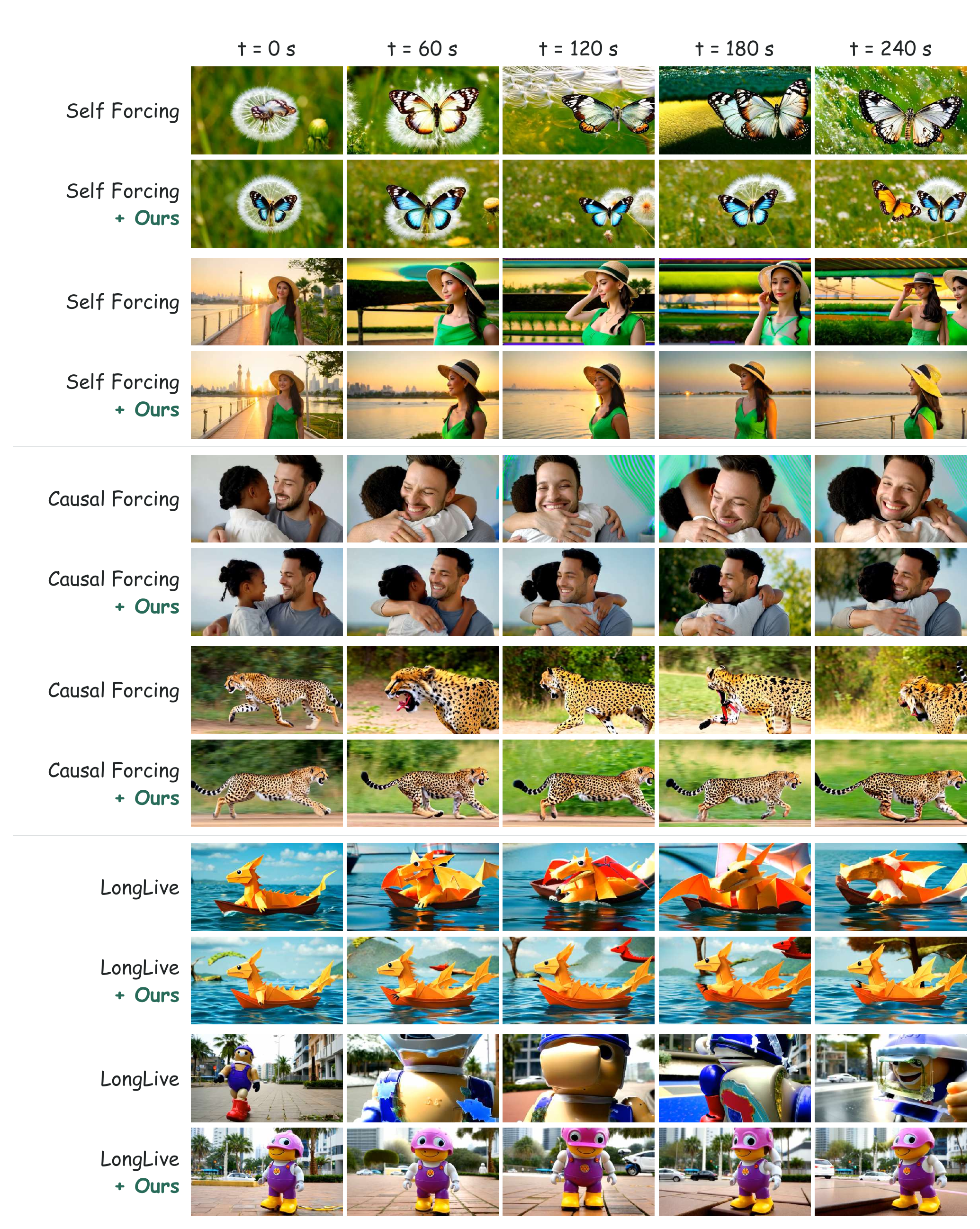}
 \caption{Main qualitative comparison over four minutes. \textit{Please refer to the supplementary videos.}}
 \label{fig:results}
\end{figure}

Qualitatively, Fig.~\ref{fig:results} shows that \ours{} preserves sharp textures, coherent scene geometry, and natural subject motion over four-minute rollouts, avoiding the progressive over-saturation and structural drift seen in the baselines (additional examples in Appendix~\ref{app:qualitative}).
Furthermore, by directly dropping historical KV tokens at inference, \ours{} reduces steady-state per-chunk latency by 11.1\% without modifying the stored cache.
On a single H20 GPU, all three backbones reach 0.64\,s per chunk at both horizons, compared with 0.72\,s for their baselines under matched inference settings (Table~\ref{tab:main}).

\subsection{Training and Inference Contributions}
\label{sec:component-study}
\begin{figure}[t]
 \centering
 \includegraphics[width=\linewidth]{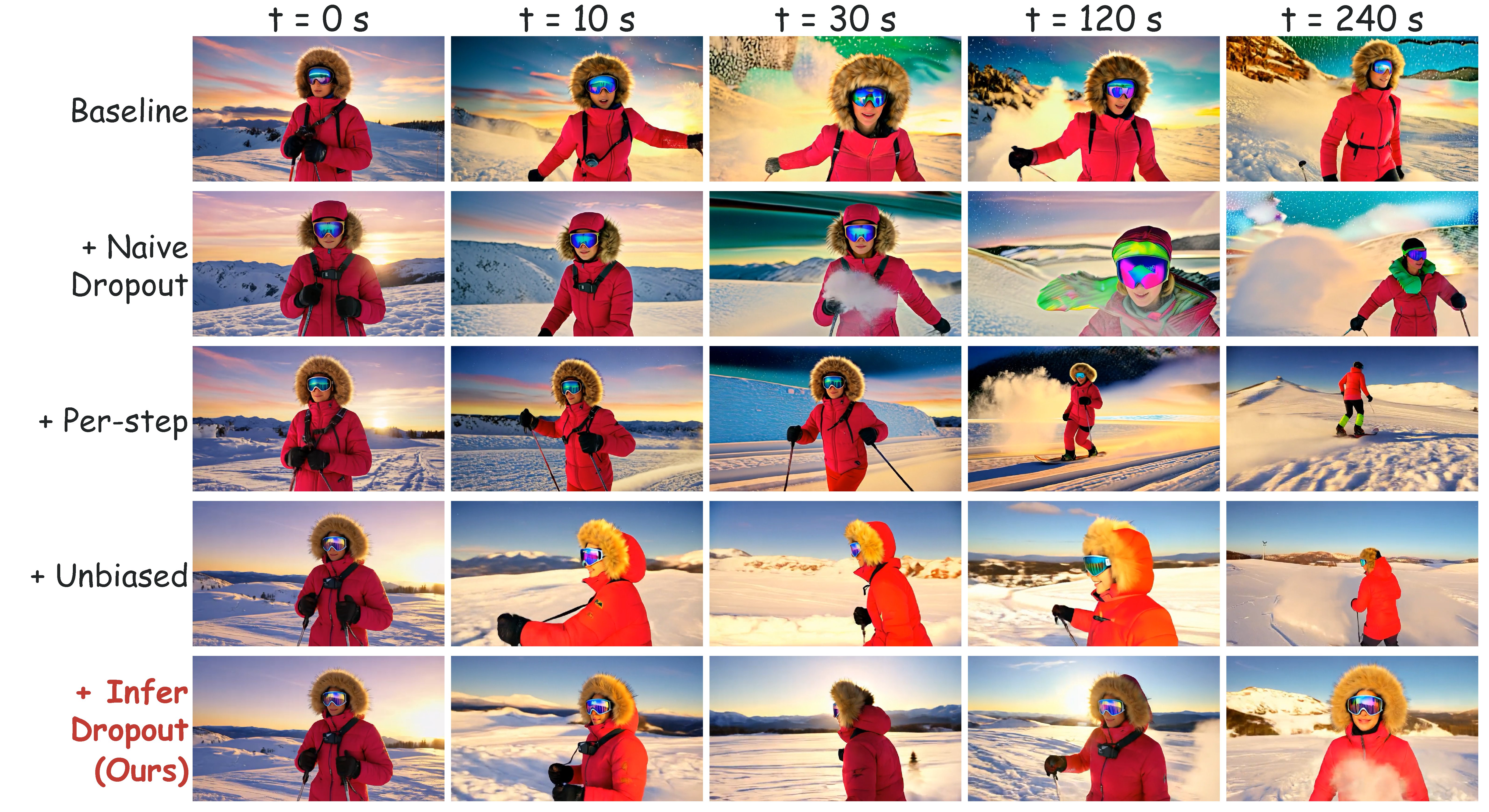}
 \caption{Qualitative examples from the cumulative component ablation. Rows successively add Naive Dropout, Per-step,
 Unbiased, and Infer Dropout (Ours).}
 \label{fig:components}
\end{figure}

% Role: setup. Align the cumulative experiment with the method's derivation.
Table~\ref{tab:component-results} and Fig.~\ref{fig:components} trace four cumulative changes to Self Forcing under matched initialization and training budgets:
(1) ``+ Naive Dropout'' directly drops a fixed subset of historical KV tokens during training;
(2) ``+ Per-step'' resamples the KV-dropping mask at each denoising step;
(3) ``+ Unbiased'' replaces KV dropping with our unbiased historical value dropout (Section~\ref{sec:history-estimator}); and
(4) ``+ Infer Dropout (Ours)'' adds historical KV dropping at inference.
The baseline and the first three variants all use standard full-history attention at inference.
Each transition isolates a change in mask scheduling, normalization, or inference efficiency.

\begin{table}[t]
 \centering
 \renewcommand{\arraystretch}{1.12}
 \caption{Cumulative component ablation on Self Forcing. The first four rows at each horizon use full-history inference; ``+ Infer Dropout (Ours)'' adds historical KV dropping at inference.}
 \label{tab:component-results}
 \vspace{4pt}
 \small
 \setlength{\tabcolsep}{4pt}
 \begin{tabular*}{\linewidth}{@{\extracolsep{\fill}}clrrrrrrr@{}}
  \toprule
  Horizon & Method & AQ$\uparrow$ & BC$\uparrow$ & DD$\uparrow$ & IQ$\uparrow$ & MS$\uparrow$ & SC$\uparrow$ & TF$\uparrow$ \\
  \midrule
  \multirow{5}{*}{60s} & Baseline & 0.582 & 0.953 & 0.693 & \underline{0.703} & \underline{0.979} & 0.965 & 0.981 \\
   & + Naive Dropout & 0.547 & \underline{0.954} & 0.441 & 0.675 & 0.975 & 0.962 & 0.981 \\
   & + Per-step & 0.557 & \textbf{0.958} & 0.649 & 0.670 & \textbf{0.983} & \textbf{0.968} & 0.979 \\
   & + Unbiased & \underline{0.586} & \underline{0.954} & \underline{0.757} & 0.699 & 0.976 & 0.957 & \textbf{0.986} \\
   & \textbf{+ Infer Dropout (Ours)} & \textbf{0.595} & 0.953 & \textbf{0.785} & \textbf{0.708} & \underline{0.979} & \underline{0.966} & \underline{0.985} \\
  \midrule
  \multirow{5}{*}{240s} & Baseline & 0.548 & 0.956 & 0.713 & 0.694 & \underline{0.979} & 0.959 & 0.971 \\
   & + Naive Dropout & 0.487 & 0.953 & 0.505 & 0.610 & 0.978 & 0.958 & 0.971 \\
   & + Per-step & 0.507 & \underline{0.958} & 0.689 & 0.648 & \underline{0.979} & \underline{0.960} & 0.977 \\
   & + Unbiased & \underline{0.555} & 0.952 & \underline{0.776} & \underline{0.695} & \textbf{0.980} & 0.954 & \textbf{0.980} \\
   & \textbf{+ Infer Dropout (Ours)} & \textbf{0.560} & \textbf{0.959} & \textbf{0.790} & \textbf{0.714} & \underline{0.979} & \textbf{0.965} & \underline{0.979} \\
  \bottomrule
 \end{tabular*}
\end{table}

% Role: evidence. Walk through the cumulative ablation clearly.
\paragraph{Why naive KV dropping fails and how unbiased value dropout fixes it.}
Directly dropping a fixed subset of historical KV tokens (``+ Naive Dropout'') severely degrades generation: at 240s, IQ drops from 0.694 to 0.610 and DD plunges from 0.713 to 0.505.
Resampling masks at each denoising step (``+ Per-step'') restores access to previously masked features, raising 240s DD from 0.505 to 0.689. Removing keys still distorts softmax normalization, leaving visual quality and dynamics below the baseline.
Replacing KV removal with unbiased historical value dropout (``+ Unbiased'') resolves this normalization bias: keeping all keys in the softmax while applying inverted dropout only to historical values lifts AQ (0.555 vs.\ 0.548) and DD (0.776 vs.\ 0.713) above the baseline at 240s, and restores IQ (0.695).
The same AQ and DD ordering holds at 60s, showing consistent gains across both evaluated generation horizons.

\paragraph{Synergy with inference-time KV dropping.}
Finally, enabling historical KV dropping at inference (``+ Infer Dropout (Ours)'') achieves the best overall performance across both horizons---further raising 240s IQ to 0.714, DD to 0.790, and SC to 0.965 while reducing inference latency.
The $2\times 2$ comparison in Appendix~\ref{app:inference-control} (Table~\ref{tab:baseline-dropout-results}) separates training and inference dropout: inference KV dropping alone improves visual quality (raising 240s IQ from 0.694 to 0.712), whereas training with unbiased value dropout drives the motion gains (boosting 240s DD from 0.734 to 0.790).
Together, the two stages improve appearance and motion with fewer historical tokens per attention call.

\subsection{Human Preference Study}
\label{sec:user-study}

\noindent
\begin{minipage}[t]{0.50\linewidth}
To complement automated metrics, we conducted a blind human preference study on 240-second videos. We randomly sampled 10 prompts from the 240s test set and paired each baseline video with the corresponding video generated with \ours{}, yielding 30 video pairs across the three backbones. Twenty evaluators were asked to select the better video in each pair considering overall visual quality and motion dynamics.
As reported in Table~\ref{tab:user-study}, evaluators strongly preferred \ours{} across all three backbones, with win rates of 95\% against Self Forcing, 96\% against Causal Forcing, and 92\% against LongLive.
\end{minipage}%
\hfill
\begin{minipage}[t]{0.46\linewidth}
 \centering
 \vspace{0pt}
 \captionsetup{hypcap=false,skip=4pt}
 \renewcommand{\arraystretch}{1.15}
 \captionof{table}{Mean human preference scores on 240s video pairs.}
 \label{tab:user-study}
 \small
 \setlength{\tabcolsep}{3pt}
 \begin{tabular*}{\linewidth}{@{\extracolsep{\fill}}lcc@{}}
  \toprule
  Baseline family & Baseline $\uparrow$ & Baseline + Ours $\uparrow$ \\
  \midrule
  Self Forcing & 0.05 & \textbf{0.95} \\
  Causal Forcing & 0.04 & \textbf{0.96} \\
  LongLive & 0.08 & \textbf{0.92} \\
  \bottomrule
 \end{tabular*}
\end{minipage}\par

\subsection{Temporal Drift}
\label{app:temporal-drift}

To examine how generation quality evolves over time, we partition each video into non-overlapping 5-second windows and evaluate quality drop (AQ/IQ) and dynamic-degree change relative to the initial 5-second window, alongside appearance drift (SC/BC) relative to the first frame (Fig.~\ref{fig:temporal-combined}; measurement details in Appendix~\ref{app:temporal-drift-protocol}).
Across all three backbones and both horizons, \ours{} consistently slows down long-term degradation.
Over 240s rollouts, \ours{} reduces average subject drift by 26\%--40\% across subsequent windows and mitigates aesthetic quality decay, while better sustaining motion dynamics on Self Forcing and Causal Forcing and keeping LongLive stable near its initial dynamic level.

\begin{figure}[t]
 \centering
 \includegraphics[width=\linewidth]{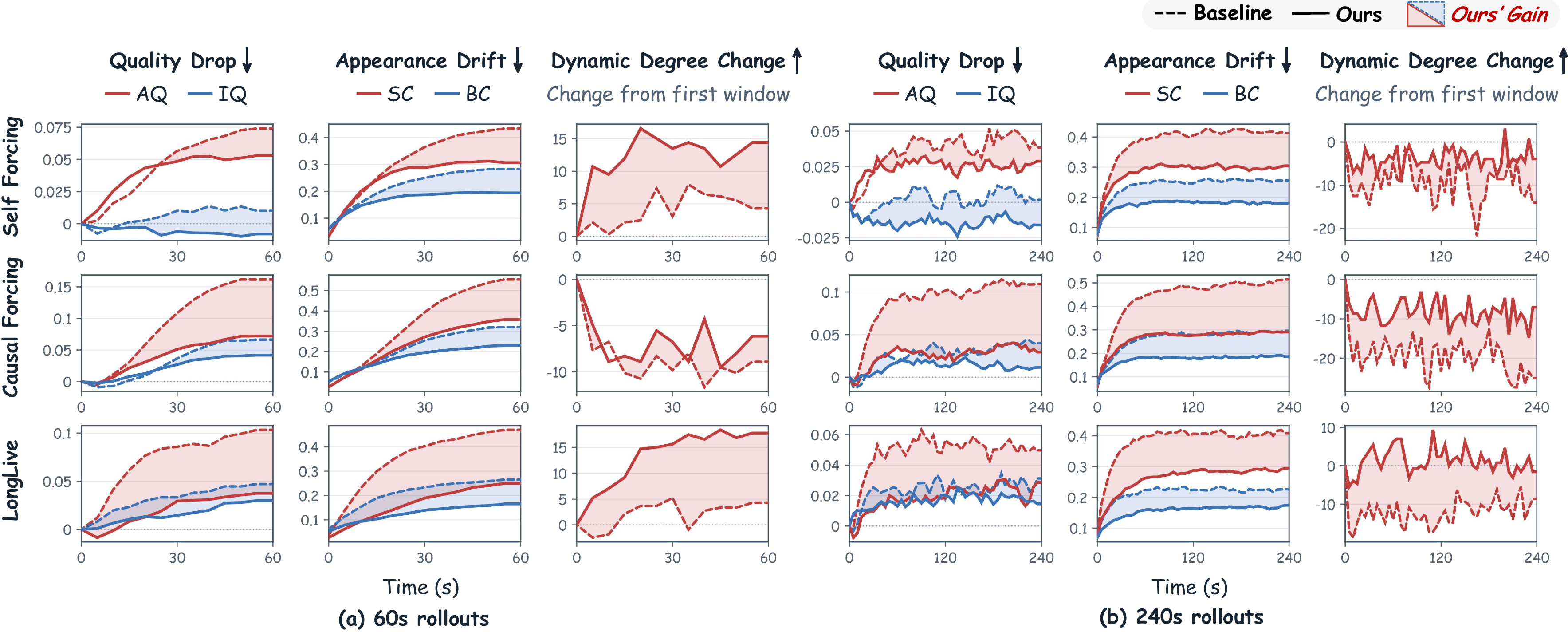}
 \caption{Temporal measurements on (a) 60s and (b) 240s rollouts.
 Columns show quality drop (AQ/IQ), appearance drift (SC/BC), and dynamic-degree change.
 Rows correspond to Self Forcing, Causal Forcing, and LongLive.}
 \label{fig:temporal-combined}
 \label{fig:temporal-240s}
 \label{fig:temporal-60s}
\end{figure}

\subsection{Further Analysis and Ablations}
\label{sec:additional-experiments}
% Role: roadmap. Direct readers to complementary experiments in the appendix.
Additional ablations and evaluations are provided in the Appendix, including
the $2\times 2$ separation of training and inference dropout (Appendix~\ref{app:inference-control}),
dropout rate sensitivity ($r\in\{0.3,0.5,0.7\}$, Appendix~\ref{sec:ratio-study}),
masking granularity comparisons (token, frame, chunk, and tube level, Appendix~\ref{app:granularity-study}),
5-second short-horizon results (Appendix~\ref{app:short-horizon}),
continuation from shared baseline-generated history (Appendix~\ref{app:history-continuation}),
multi-prompt generation and text--video alignment (Appendices~\ref{app:multi-prompt} and~\ref{app:text-video-alignment}),
and additional four-minute qualitative results alongside top-$k$ inference comparisons (Appendix~\ref{app:qualitative}).

\section{Limitations}
\label{sec:limitations}
% Role: limitation. Bound the observed benefits by generation horizon and rate trade-offs.
On 5-second videos, where error accumulation is minimal, \ours{} boosts dynamic degree across all three backbones but performs comparably on visual quality, with minor drops in motion smoothness and temporal flickering (Appendix~\ref{app:short-horizon}).
Moreover, we use a single uniform dropout rate ($r=0.5$, $\rho=0.5$) across chunks, steps, and heads. Overly aggressive dropping ($r=0.7$) raises imaging quality and consistency but collapses motion (Appendix~\ref{sec:ratio-study}); adapting dropout schedules to rollout horizon or layer depth remains promising future work.

\section{Conclusion}
\label{sec:conclusion}
% Role: method synthesis and takeaway.
We introduced \textbf{\ours{}}, a simple regularization method that prevents autoregressive video generators from over-relying on imperfect cached history. By resampling history masks across denoising steps and applying inverted dropout exclusively to historical values while keeping all keys intact in the softmax, \ours{} injects step-wise regularization noise without biasing attention weights or altering the training objective. Models trained this way become naturally resilient to incomplete history, enabling direct historical KV dropping at inference to cut steady-state per-chunk latency by 11.1\% while improving visual quality, motion dynamics, and temporal stability across Self Forcing, Causal Forcing, and LongLive on 60- and 240-second rollouts. Keeping the cache intact leaves historical tokens available for later attention calls, including tokens skipped at the current step. This separates the cost of reading history from the amount retained in memory: each call can use a different subset while preserving the backbone's existing cache policy. More broadly, regularizing how a generator attends to its KV cache is as critical as how that cache is trained, offering a lightweight, orthogonal path toward stable minute-scale video synthesis. This makes history selection a practical control over generation quality and inference cost throughout long autoregressive rollouts.

\label{sec:main-end}

\bibliography{references}
\bibliographystyle{sjtu_preprint}

\clearpage
\appendix

\section{Analysis of \ours{}}
\label{app:analysis}

\subsection{Bias from Direct KV Removal}
\label{app:renormalization}
In Section~\ref{sec:naive-dropout}, we noted that directly removing masked historical KV pairs before computing attention biases the output even when the query, key, and value tensors are fixed. Here we make this normalization shift explicit.

For fixed $(Q,K,V)$ independent of the mask $M$, let $Z_{i,H}=\sum_{j\in H_b}e^{\ell_{ij}}$ denote the unnormalized softmax mass of the historical tokens, $Z_{i,C}=\sum_{j\in C_b}e^{\ell_{ij}}>0$ the mass of the always-retained tokens in $C_b$, and $Z_{i,H}(M)=\sum_{j\in H_b}m_je^{\ell_{ij}}$ the surviving historical mass under mask $M$. The full-cache denominator is $Z_i = Z_{i,H} + Z_{i,C}$, while the masked denominator under direct KV removal is $Z_i(M) = Z_{i,H}(M) + Z_{i,C}$. Whenever at least one historical token is dropped, $Z_i(M) < Z_i$, which uniformly inflates the attention weight of every surviving token by a factor of $Z_i/Z_i(M) \ge 1$. At the same time, because $Z_{i,C}$ is unchanged, the total attention mass assigned to history strictly decreases:
\begin{equation}
 \begin{aligned}
 \sum_{j\in H_b}\frac{m_je^{\ell_{ij}}}{Z_i(M)}
 &=\frac{Z_{i,H}(M)}{Z_{i,H}(M)+Z_{i,C}}\\
 &\le\frac{Z_{i,H}}{Z_{i,H}+Z_{i,C}}
 =\sum_{j\in H_b}\alpha_{ij}.
 \end{aligned}
 \label{eq:historical-mass}
\end{equation}
All of the lost historical attention mass is shifted onto the current-chunk tokens in $C_b$. Because attention values $v_j$ are vector-valued and can point in arbitrary directions, this uniform inflation of surviving weights does not compensate for the missing historical terms, resulting in a biased estimator of $a_i$.

To see this concretely, consider a minimal example with one historical token and one current-chunk token having equal attention logits ($\ell_{i1} = \ell_{i2}$), scalar values $(v_1, v_2) = (1, 0)$, and retention probability $p=1/2$. Full-cache attention assigns weight $1/2$ to each token and outputs $a_i = 1/2$. Under direct KV removal, retaining the historical token yields $a_i^{\mathrm{drop}} = 1/2$, while dropping it leaves only the current token and yields $a_i^{\mathrm{drop}} = 0$. Since both outcomes occur with probability $1/2$, the expected output is $\E_M[a_i^{\mathrm{drop}}] = 1/4 \neq a_i$. In contrast, unbiased historical value dropout keeps both keys in the softmax (fixing both attention weights at $1/2$) and rescales the retained historical value by $1/p = 2$. It therefore returns $1$ when the historical token is kept and $0$ when it is masked, recovering $\E_M[\widehat a_i] = 1/2 = a_i$ in expectation.

\section{Experimental and Implementation Details}
\label{app:implementation}

\subsection{Experimental Settings}
\label{app:experimental-setup}
We evaluate \ours{} across three autoregressive video diffusion backbones---Self Forcing \citep{huang2025selfforcing}, Causal Forcing \citep{zhu2026causalforcing}, and LongLive \citep{yang2025longlive}---at 5s, 60s, and 240s generation horizons. For each backbone, we integrate \ours{} directly into the self-attention layers without changing the underlying architecture, noise schedule, or training objective. All ablation studies are conducted on Self Forcing with matched initialization and training budgets so that differences can be attributed directly to the dropout design. Unless stated otherwise, we use a training dropout rate of $r=0.5$ (retention probability $p=0.5$) and an inference keep ratio of $\rho=0.5$.

\paragraph{Evaluation prompts.}
Following Self Gradient Forcing \citep{zhuang2026sgf}, we evaluate short 5-second clips on standard VBench prompts, 60-second rollouts on VBench-Long prompts (326 prompts), and 240-second rollouts on MovieGen prompts (128 prompts). Within each horizon, every baseline and its \ours{} counterpart are evaluated on the exact same set of prompts and random seeds for a paired comparison.

\paragraph{Metrics.}
\label{app:metrics}
Following VBench \citep{huang2023vbench}, we evaluate seven complementary quality dimensions, where higher values indicate better performance across all metrics:
\begin{itemize}
 \item \textbf{Aesthetic Quality (AQ)} assesses the artistic appeal, layout, and visual attractiveness of generated frames using the LAION aesthetic predictor.
 \item \textbf{Imaging Quality (IQ)} measures frame-level technical fidelity and low-level distortions (such as blur, noise, and over-exposure) using the MUSIQ image quality assessment model.
 \item \textbf{Subject Consistency (SC)} evaluates whether foreground subjects preserve their identity and appearance across frames via frame-wise cosine similarity of DINO features.
 \item \textbf{Background Consistency (BC)} measures the temporal stability of the scene and environment via frame-wise cosine similarity of CLIP features.
 \item \textbf{Dynamic Degree (DD)} measures the proportion of generated clips classified as dynamic based on RAFT optical-flow motion magnitude, reflecting whether the video exhibits genuine motion rather than remaining nearly static.
 \item \textbf{Motion Smoothness (MS)} assesses whether motion trajectories are smooth and physically plausible without jitter, using the AMT video frame interpolation prior.
 \item \textbf{Temporal Flickering (TF)} captures high-frequency frame-to-frame luminance and texture fluctuations via mean absolute differences between consecutive frames (higher TF indicates less flickering).
\end{itemize}
Reading visual quality and consistency metrics alongside DD is particularly important in minute-scale video evaluation, as a generator that collapses toward near-static frames can achieve artificially high BC, SC, MS, and TF scores while failing to produce meaningful motion.

\paragraph{Temporal drift measurements.}
\label{app:temporal-drift-protocol}
In Section~\ref{app:temporal-drift} (Fig.~\ref{fig:temporal-combined}), we analyze how generation quality and appearance evolve over the course of a rollout. Each 60s (326 prompts) and 240s (128 prompts) video is partitioned into non-overlapping 5-second windows, and metrics are averaged across all test videos. Specifically, quality drop measures the decrease in AQ or IQ relative to the first 5-second window; subject and background appearance drift are computed as one minus the mean frame-wise cosine similarity (clipped to $[0,1]$) to the video's first frame using DINO and CLIP features, respectively; and dynamic-degree change measures the difference in the percentage of clips classified as dynamic relative to the first 5-second window.

\subsection{Training and Inference Algorithms}
\label{app:algorithms}
Algorithms~\ref{alg:training} and~\ref{alg:inference} detail the training and inference procedures of \ours{}. During training (Algorithm~\ref{alg:training}), we sample binary retention masks $m_j^{(s)} \sim \operatorname{Bernoulli}(p)$ independently across historical token positions $j$ and denoising steps $s$, sharing each step's mask across chunks, layers, and heads. For each chunk $b$, the denoiser $\mathsf{D}_\theta$ conditions on the current KV cache $\mathcal{C}$ under the step-indexed mask $M^{(s)}$, and the final context-refresh pass $\mathsf{Refresh}_\theta$ reuses the chunk's exit-step mask $M^{(s_b)}$ when encoding the new chunk into $\mathcal{C}$. Inside \textsc{TrainAttention}, inverted dropout is applied only to a temporary copy $\widetilde V$ of the historical values while keeping all keys intact in the softmax, leaving the stored KV cache unchanged. During inference (Algorithm~\ref{alg:inference}), \ours{} retains all sink and current-chunk tokens $C_b$ and directly drops non-sink historical KV pairs according to keep ratio $\rho$, shortening the active key-value sequence passed to standard attention without value rescaling.

\begin{algorithm}[!htbp]
 \caption{\ours{} training: step-dependent unbiased historical value dropout}
 \label{alg:training}
 \small
 \begin{algorithmic}[1]
  \Require Text $c$, chunk noise $z_{1:B}$, timesteps $t_{1:S}$,
    baseline exit steps $s_{1:B}$, dropout rate $r\in[0,1)$
  \Ensure Generated chunks $(\widehat x_1,\ldots,\widehat x_B)$ for the baseline training objectives
  \State $p\gets1-r$; initialize history cache $\mathcal C\gets\varnothing$
  \State Sample $m_j^{(s)}\sim\operatorname{Bernoulli}(p)$ for every token $j$ and step $s$
  \Statex \hspace{\algorithmicindent}\Comment{Independent draws; reuse $M^{(s)}$ across chunks, layers, and heads}
  \For{$b=1,\ldots,B$}
   \State $u\gets z_b$
   \For{$s=1,\ldots,s_b$}
    \State $\widehat x_b\gets\mathsf{D}_\theta(u,t_s,c,\mathcal C;M^{(s)})$
    \If{$s<s_b$}
     \State $u\gets\mathsf{ReNoise}(\widehat x_b,t_{s+1})$
    \EndIf
   \EndFor
   \State $\mathcal C\gets\mathsf{Refresh}_\theta(\widehat x_b,c,\mathcal C;M^{(s_b)})$
     \Comment{Reuse the exit-step mask}
  \EndFor
  \State \Return $(\widehat x_1,\ldots,\widehat x_B)$
  \Statex
  \Function{TrainAttention}{$Q,K,V,H_b;M^{(s)},p$}
   \State $\widetilde V\gets\Call{Copy}{V}$ \Comment{Temporary values; stored KV is unchanged}
   \State $\widetilde v_j\gets(m_j^{(s)}/p)v_j$ for all $j\in H_b$
     \Comment{Inverted dropout on historical values}
   \State $\alpha\gets\operatorname{softmax}(QK^\top/\sqrt d)$
     \Comment{Keep all keys}
   \State \Return $\alpha\widetilde V$
  \EndFunction
 \end{algorithmic}
\end{algorithm}

\begin{algorithm}[!htbp]
 \caption{\ours{} inference: sink-preserving historical KV dropping}
 \label{alg:inference}
 \small
 \begin{algorithmic}[1]
  \Require $Q,K,V$, non-sink history $H_b$, sink and current tokens $C_b$,
    keep ratio $\rho\in(0,1]$
  \Ensure Attention output $O$
  \State Sample a retained historical subset $R_b\subseteq H_b$ with keep ratio $\rho$
  \State $I_{b}\gets C_b \cup R_{b}$ \Comment{Always keep sink and current tokens}
  \State $(K',V')\gets(K[I_{b}],V[I_{b}])$
    \Comment{Select both keys and values}
  \State $O\gets\operatorname{softmax}(Q{K'}^{\top}/\sqrt d)\,V'$
    \Comment{No value rescaling}
  \State \Return $O$ \Comment{Apply the baseline head concatenation and projection}
 \end{algorithmic}
\end{algorithm}

\subsection{Training Configuration and Inference Protocol}
\label{app:configuration}
\paragraph{Baseline-aligned training.}
For each Wan-based backbone \citep{wan2025wan}---Self Forcing, Causal Forcing, and LongLive---we preserve its default training hyperparameters, including optimizer settings, learning rates, batch size, noise schedule, and generator/score-model update schedules. \ours{} is integrated directly into the self-attention layers without introducing auxiliary losses or extra learnable parameters.

\paragraph{Chunkwise inference.}
Following standard chunkwise autoregressive generation \citep{huang2025selfforcing,zhuang2026sgf}, each chunk of three latent frames is denoised jointly while conditioning on the KV cache of preceding chunks. For long-horizon generation, the cache retains the initial sink frames together with a sliding window of recent history according to each backbone's default context policy. At inference, \ours{} directly drops non-sink historical KV pairs with keep ratio $\rho$ while leaving sink tokens, current-chunk tokens, and the stored KV cache untouched.

\paragraph{Steady-state chunk latency.}
\label{app:latency}
The latency reported in Table~\ref{tab:main} measures the wall-clock time required to generate one continuation chunk (three latent frames) in steady state, once the sliding-window KV cache is fully populated. Unlike first-frame latency from an empty cache---where no eligible history exists---steady-state continuation chunks attend to the full sliding-window cache, so dropping historical KV tokens directly shortens the attention sequence. All baselines and their \ours{} counterparts are benchmarked under identical spatial resolution, chunk size, and denoising schedules on a single NVIDIA H20 GPU. Dropping historical KV tokens at inference reduces steady-state chunk latency from 0.72s to 0.64s, corresponding to an 11.1\% latency reduction.

\section{Additional Quantitative Experiments}
\label{app:additional-experiments}

\FloatBarrier
\subsection{Separating Dropout Training and Inference Selection}
\label{app:inference-control}
Table~\ref{tab:baseline-dropout-results} organizes the Self
Forcing results into a $2\times2$ comparison of training-time unbiased value dropout (on/off) and inference-time historical KV dropping with $\rho=0.5$ (on/off).

\begin{table}[!htbp]
 \centering
 \renewcommand{\arraystretch}{1.12}
 \caption{Training dropout $\times$ inference KV dropping on Self Forcing.
 ``Train'' denotes step-dependent unbiased value dropout; ``Infer''
 denotes historical KV dropping with $\rho=0.5$.}
 \label{tab:baseline-dropout-results}
 \vspace{4pt}
 \small
 \setlength{\tabcolsep}{4pt}
 \begin{tabular*}{\linewidth}{@{\extracolsep{\fill}}cccrrrrrrr@{}}
  \toprule
  Horizon & Train & Infer & AQ$\uparrow$ & BC$\uparrow$ & DD$\uparrow$ & IQ$\uparrow$ & MS$\uparrow$ & SC$\uparrow$ & TF$\uparrow$ \\
  \midrule
  \multirow{4}{*}{60s} & Off & Off & 0.582 & 0.953 & 0.693 & 0.703 & \textbf{0.979} & 0.965 & 0.981 \\
   & On & Off & 0.586 & \textbf{0.954} & 0.757 & 0.699 & 0.976 & 0.957 & \textbf{0.986} \\
   & Off & On & 0.587 & 0.952 & 0.726 & 0.704 & \textbf{0.979} & \textbf{0.966} & 0.982 \\
   & On & On & \textbf{0.595} & 0.953 & \textbf{0.785} & \textbf{0.708} & \textbf{0.979} & \textbf{0.966} & 0.985 \\
  \midrule
  \multirow{4}{*}{240s} & Off & Off & 0.548 & 0.956 & 0.713 & 0.694 & 0.979 & 0.959 & 0.971 \\
   & On & Off & 0.555 & 0.952 & 0.776 & 0.695 & \textbf{0.980} & 0.954 & \textbf{0.980} \\
   & Off & On & 0.556 & 0.958 & 0.734 & 0.712 & 0.979 & 0.960 & 0.976 \\
   & On & On & \textbf{0.560} & \textbf{0.959} & \textbf{0.790} & \textbf{0.714} & 0.979 & \textbf{0.965} & 0.979 \\
  \bottomrule
 \end{tabular*}
\end{table}

% Role: evidence. Separate marginal training and inference effects.
Both stages contribute complementary gains across 60s and 240s rollouts.
Applying historical KV dropping at inference alone (Off/On vs.\ Off/Off) already improves visual fidelity and moderately increases motion: at 240s, IQ increases from 0.694 to 0.712, AQ from 0.548 to 0.556, and DD from 0.713 to 0.734, as dropping part of the history weakens error propagation across chunks.
Conversely, enabling unbiased value dropout during training alone (On/Off vs.\ Off/Off) provides the primary boost in motion dynamics, raising DD from 0.693 to 0.757 at 60s and from 0.713 to 0.776 at 240s, though with slightly lower SC when paired with full-history inference (0.957 at 60s and 0.954 at 240s).
Combining both stages in \ours{} (On/On) resolves this trade-off and achieves the highest AQ, IQ, and DD at both horizons (0.595 AQ, 0.708 IQ, and 0.785 DD at 60s; 0.560 AQ, 0.714 IQ, and 0.790 DD at 240s) while restoring SC above the baseline (0.966 at 60s and 0.965 at 240s).

\begin{figure}[!htbp]
 \centering
 \includegraphics[width=\linewidth]{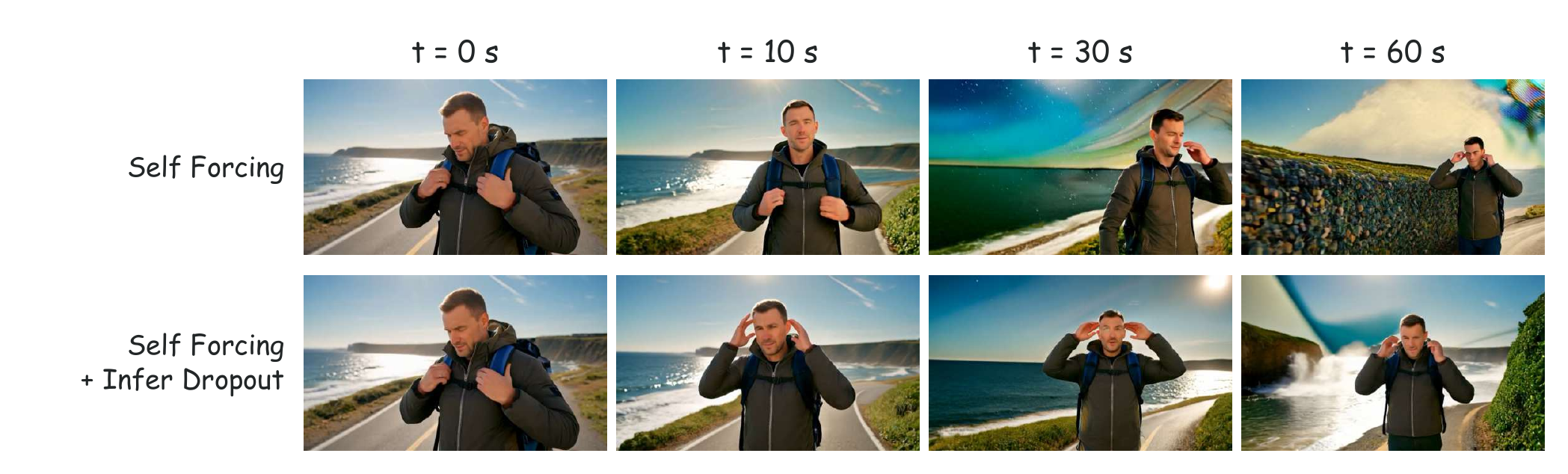}
 \caption{Inference-only history dropout on Self Forcing.
 Both rows use the Self Forcing checkpoint; ``+ Infer Dropout'' applies
 historical KV dropping only during inference, without additional
 training. Frames are shown at 0, 10, 30, and 60 seconds.}
 \label{fig:baseline-inference-dropout}
\end{figure}

Fig.~\ref{fig:baseline-inference-dropout} compares Self Forcing with
inference-only history dropout. Both rows use the Self Forcing checkpoint
without additional training, and ``+ Infer Dropout'' enables historical KV
dropping only at inference.
At 30s, Self Forcing develops pronounced color shifts and distorted
sky textures, while inference-only dropout retains a clearer sky
and coastline. By 60s, background distortions are visible in both
rollouts.

\FloatBarrier
\subsection{How Does the Dropout Rate Affect Generation?}
\label{sec:ratio-study}
Table~\ref{tab:ratio-results} evaluates the sensitivity of \ours{} to the joint dropout rate $r=1-\rho\in\{0.3,0.5,0.7\}$ on Self Forcing at both 60s and 240s.
At a mild rate of $r=0.3$, the model already exhibits strong motion dynamics (0.787 DD at 60s and 0.793 at 240s), but retains enough historical errors that aesthetic and imaging quality stay near the baseline: AQ is 0.581 (vs.\ 0.582) at 60s and 0.548 (matching the baseline) at 240s, while IQ improves at 240s (0.707 vs.\ 0.694) but not at 60s (0.702 vs.\ 0.703).
Increasing the dropout rate to $r=0.5$ consistently improves AQ (0.581 to 0.595 at 60s; 0.548 to 0.560 at 240s), IQ (0.702 to 0.708 at 60s; 0.707 to 0.714 at 240s), and subject consistency while preserving high motion dynamics (0.785 DD at 60s and 0.790 at 240s).
Raising the rate further to $r=0.7$ pushes imaging quality (IQ) and consistency (BC and SC) even higher (reaching 0.734 IQ and 0.985 SC at 240s, though AQ dips slightly relative to $r=0.5$ at both horizons), but discards too much historical motion context, causing DD to collapse sharply from 0.785 to 0.390 at 60s and from 0.790 to 0.362 at 240s.
We therefore adopt $r=0.5$ ($\rho=0.5$) as the default configuration, balancing visual quality, consistency, and dynamic motion.

\begin{table}[!htbp]
 \centering
 \renewcommand{\arraystretch}{1.12}
 \caption{Effect of the dropout rate $r=1-\rho$ on Self Forcing.}
 \label{tab:ratio-results}
 \vspace{4pt}
 \small
 \setlength{\tabcolsep}{2pt}
 \begin{tabular*}{\linewidth}{@{\extracolsep{\fill}}ccrrrrrrr@{}}
  \toprule
  Horizon & $r=1-\rho$ & AQ$\uparrow$ & BC$\uparrow$ & DD$\uparrow$ & IQ$\uparrow$ & MS$\uparrow$ & SC$\uparrow$ & TF$\uparrow$ \\
  \midrule
  \multirow{3}{*}{60s} & 0.3 & 0.581 & \underline{0.953} & \textbf{0.787} & 0.702 & 0.978 & 0.959 & \underline{0.984} \\
   & 0.5 & \textbf{0.595} & \underline{0.953} & \underline{0.785} & \underline{0.708} & \underline{0.979} & \underline{0.966} & \textbf{0.985} \\
   & 0.7 & \underline{0.585} & \textbf{0.970} & 0.390 & \textbf{0.724} & \textbf{0.990} & \textbf{0.988} & 0.979 \\
  \midrule
  \multirow{3}{*}{240s} & 0.3 & 0.548 & 0.957 & \textbf{0.793} & 0.707 & 0.976 & 0.960 & \underline{0.979} \\
   & 0.5 & \textbf{0.560} & \underline{0.959} & \underline{0.790} & \underline{0.714} & \underline{0.979} & \underline{0.965} & \underline{0.979} \\
   & 0.7 & \underline{0.558} & \textbf{0.971} & 0.362 & \textbf{0.734} & \textbf{0.991} & \textbf{0.985} & \textbf{0.980} \\
  \bottomrule
 \end{tabular*}
\end{table}

\FloatBarrier
\subsection{How Does History Masking Granularity Affect Generation?}
\label{app:granularity-study}
\begin{figure}[!htbp]
 \centering
 \includegraphics[width=\linewidth]{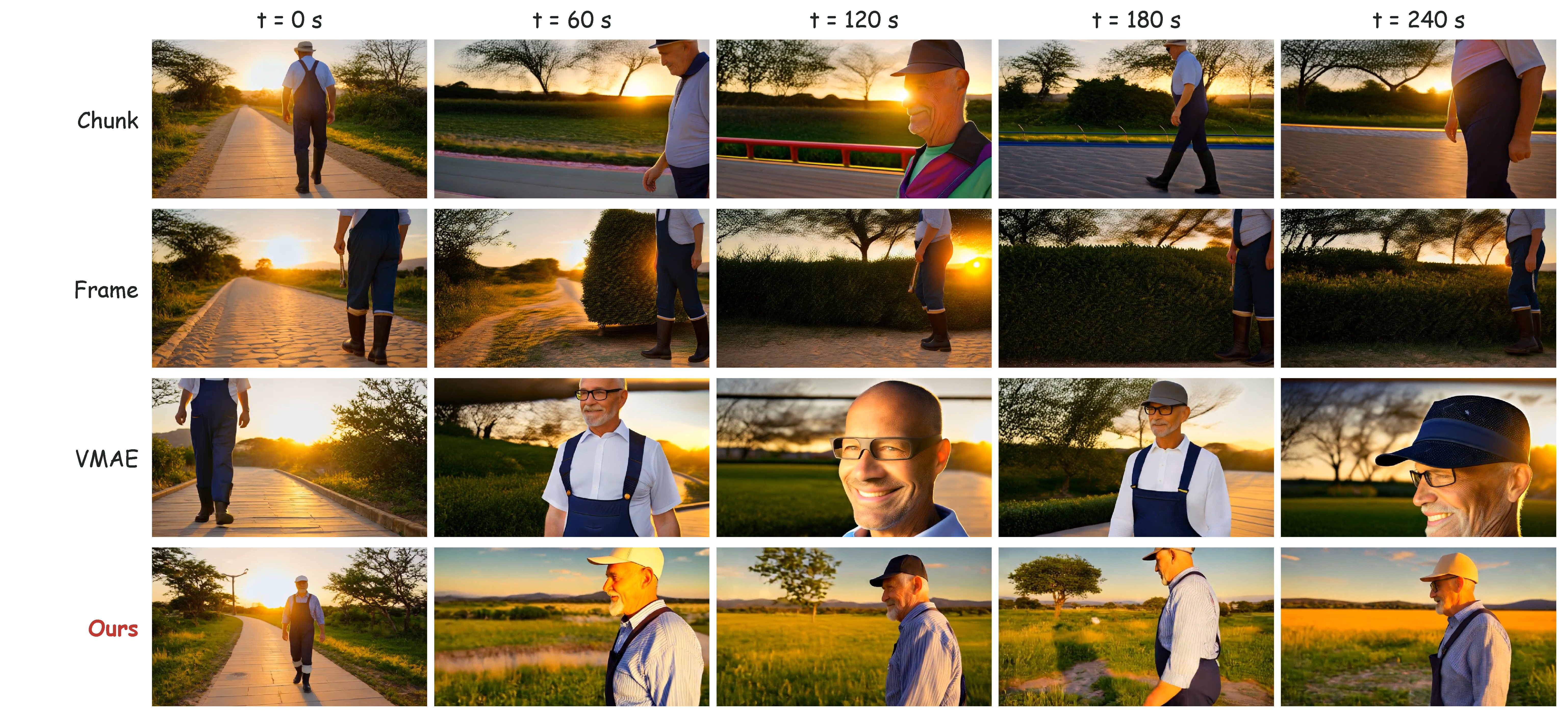}
 \caption{Masking-granularity examples at 0, 60, 120, 180, and 240 seconds
 (Table~\ref{tab:granularity-results}).}
 \label{fig:granularity}
\end{figure}

We compare token-level history dropout against coarser masking units during both training and inference on Self Forcing (Table~\ref{tab:granularity-results} and Fig.~\ref{fig:granularity}).
Specifically, ``Chunk'' drops entire historical chunks at once, ``Frame'' drops entire historical frames, and ``VMAE'' applies tube-level masking following VideoMAE \citep{tong2022videomae} (sharing a single spatial mask across time, without adding a reconstruction objective).
At 60s, Chunk and Frame achieve slightly higher AQ (0.599 and 0.596 vs.\ 0.595 for \ours{}), but this comes at the cost of severe motion loss: DD drops from 0.785 (\ours{}) to 0.568 (Chunk) and 0.441 (Frame).
The gap widens at 240s, where token-level \ours{} achieves the highest AQ (0.560), IQ (0.714), and DD (0.790), outperforming Chunk (0.537 DD), Frame (0.408 DD), and VMAE (0.620 DD).
Because coarse masking removes contiguous spatiotemporal regions at once, it disrupts short-range motion cues, whereas token-level dropout preserves fine-grained temporal continuity while still regularizing historical reliance. Qualitative examples in Fig.~\ref{fig:granularity} further show that token-level \ours{} avoids the visual degradation and motion stagnation seen in coarser variants.

\begin{table}[!htbp]
 \centering
 \renewcommand{\arraystretch}{1.12}
 \caption{Masking granularity comparison on Self Forcing. Chunk, Frame, and VMAE
 apply chunk-level, frame-level, and tube-level (VideoMAE)
 masking during both training and inference.}
 \label{tab:granularity-results}
 \vspace{4pt}
 \small
 \setlength{\tabcolsep}{3pt}
 \begin{tabular*}{\linewidth}{@{\extracolsep{\fill}}clrrrrrrr@{}}
  \toprule
  Horizon & Method & AQ$\uparrow$ & BC$\uparrow$ & DD$\uparrow$ & IQ$\uparrow$ & MS$\uparrow$ & SC$\uparrow$ & TF$\uparrow$ \\
  \midrule
  \multirow{4}{*}{60s} & Chunk & \textbf{0.599} & 0.940 & 0.568 & \underline{0.700} & 0.975 & 0.961 & \textbf{0.993} \\
   & Frame & \underline{0.596} & 0.946 & 0.441 & \underline{0.700} & 0.975 & \underline{0.963} & \underline{0.985} \\
   & VMAE & 0.590 & \underline{0.949} & \underline{0.637} & 0.696 & \textbf{0.981} & \underline{0.963} & 0.979 \\
   & \textbf{Ours} & 0.595 & \textbf{0.953} & \textbf{0.785} & \textbf{0.708} & \underline{0.979} & \textbf{0.966} & \underline{0.985} \\
  \midrule
  \multirow{4}{*}{240s} & Chunk & 0.547 & 0.955 & 0.537 & 0.680 & 0.974 & 0.962 & \textbf{0.986} \\
   & Frame & 0.544 & 0.955 & 0.408 & 0.699 & 0.975 & 0.961 & \underline{0.982} \\
   & VMAE & \underline{0.548} & \textbf{0.961} & \underline{0.620} & \underline{0.703} & \textbf{0.980} & \textbf{0.969} & 0.976 \\
   & \textbf{Ours} & \textbf{0.560} & \underline{0.959} & \textbf{0.790} & \textbf{0.714} & \underline{0.979} & \underline{0.965} & 0.979 \\
  \bottomrule
 \end{tabular*}
\end{table}

\FloatBarrier
\subsection{Does \ours{} Also Help Short Videos?}
\label{app:short-horizon}

Table~\ref{tab:main-5s} evaluates \ours{} on short 5-second videos across Self Forcing, Causal Forcing, and LongLive.
Because 5-second rollouts span only a small number of chunks, autoregressive error accumulation is still minimal, leaving little room for \ours{} to improve long-term visual quality or consistency.
Across all three backbones, AQ, IQ, BC, and SC remain close to baseline levels (with slight variations in either direction), while MS and TF decrease slightly (e.g., 0.982 to 0.980 MS on Self Forcing).
At the same time, \ours{} consistently increases dynamic degree across every backbone (from 0.767 to 0.858 on Self Forcing, 0.550 to 0.675 on Causal Forcing, and 0.756 to 0.822 on LongLive).
These results confirm that \ours{} is primarily designed to address error propagation in minute-scale generation rather than short-clip synthesis.

\begin{table}[!htbp]
 \centering
 \renewcommand{\arraystretch}{1.12}
 \caption{5-second comparison with inference keep ratio $\rho=0.5$.
 Better scores within each baseline/ours pair are \textbf{bold};
 tied scores are bold for both methods.}
 \label{tab:main-5s}
 \vspace{4pt}
 \small
 \setlength{\tabcolsep}{3pt}
 \begin{tabular*}{\linewidth}{@{\extracolsep{\fill}}clrrrrrrr@{}}
  \toprule
  Horizon & Method & AQ$\uparrow$ & BC$\uparrow$ & DD$\uparrow$ & IQ$\uparrow$ & MS$\uparrow$ & SC$\uparrow$ & TF$\uparrow$ \\
  \midrule
  \multirow{6}{*}{5s} & Self Forcing & \textbf{0.636} & \textbf{0.944} & 0.767 & 0.704 & \textbf{0.982} & 0.960 & \textbf{0.978} \\
   & Self Forcing + Ours & 0.634 & 0.943 & \textbf{0.858} & \textbf{0.706} & 0.980 & \textbf{0.961} & 0.973 \\
  \cmidrule(l){2-9}
   & Causal Forcing & \textbf{0.643} & \textbf{0.957} & 0.550 & \textbf{0.715} & \textbf{0.986} & \textbf{0.974} & \textbf{0.988} \\
   & Causal Forcing + Ours & \textbf{0.643} & 0.950 & \textbf{0.675} & 0.713 & 0.985 & 0.972 & 0.980 \\
  \cmidrule(l){2-9}
   & LongLive & 0.638 & \textbf{0.945} & 0.756 & 0.709 & \textbf{0.977} & \textbf{0.956} & \textbf{0.973} \\
   & LongLive + Ours & \textbf{0.643} & 0.943 & \textbf{0.822} & \textbf{0.711} & 0.974 & 0.953 & 0.968 \\
  \bottomrule
 \end{tabular*}
\end{table}

\FloatBarrier
\subsection{Continuation from Baseline-Generated History}
\label{app:history-continuation}

Can \ours{} still help when the historical cache already contains baseline generation artifacts?
To test this, we let each baseline generate the first 10 seconds of video, and then continue generation from that exact shared KV cache and noise state up to 60 seconds using either the baseline or \ours{}.
Evaluating the complete 60-second videos (Table~\ref{tab:history-continuation}), \ours{} consistently improves AQ, IQ, and DD across all three backbones while also matching or improving BC, SC, MS, and TF.
Specifically, AQ rises from 0.582 to 0.598 on Self Forcing, from 0.562 to 0.602 on Causal Forcing, and from 0.573 to 0.595 on LongLive, while DD increases from 0.693 to 0.765, 0.451 to 0.553, and 0.709 to 0.773, respectively.
This demonstrates that history dropout helps models resist and recover from imperfect cached context even when applied mid-rollout from a shared baseline prefix.

\begin{table}[!htbp]
 \centering
 \renewcommand{\arraystretch}{1.12}
 \caption{60s generation from a shared 10s baseline-generated prefix.}
 \label{tab:history-continuation}
 \vspace{4pt}
 \small
 \setlength{\tabcolsep}{3pt}
 \begin{tabular*}{\linewidth}{@{\extracolsep{\fill}}llrrrrrrr@{}}
  \toprule
  Backbone & Continuation & AQ$\uparrow$ & BC$\uparrow$ & DD$\uparrow$ & IQ$\uparrow$ & MS$\uparrow$ & SC$\uparrow$ & TF$\uparrow$ \\
  \midrule
  \multirow{2}{*}{Self Forcing} & Baseline & 0.582 & 0.953 & 0.693 & 0.703 & 0.979 & 0.965 & 0.981 \\
   & Baseline + Ours & \textbf{0.598} & \textbf{0.954} & \textbf{0.765} & \textbf{0.706} & \textbf{0.980} & \textbf{0.966} & \textbf{0.982} \\
  \midrule
  \multirow{2}{*}{Causal Forcing} & Baseline & 0.562 & 0.958 & 0.451 & 0.702 & \textbf{0.986} & 0.964 & 0.982 \\
   & Baseline + Ours & \textbf{0.602} & \textbf{0.960} & \textbf{0.553} & \textbf{0.709} & \textbf{0.986} & \textbf{0.970} & \textbf{0.983} \\
  \midrule
  \multirow{2}{*}{LongLive} & Baseline & 0.573 & 0.951 & 0.709 & 0.694 & 0.975 & 0.960 & \textbf{0.982} \\
   & Baseline + Ours & \textbf{0.595} & \textbf{0.958} & \textbf{0.773} & \textbf{0.698} & \textbf{0.978} & \textbf{0.968} & \textbf{0.982} \\
  \bottomrule
 \end{tabular*}
\end{table}

\FloatBarrier
\subsection{Multi-Prompt Video Generation}
\label{app:multi-prompt}

\begin{figure}[!htbp]
 \centering
 \includegraphics[width=\linewidth]{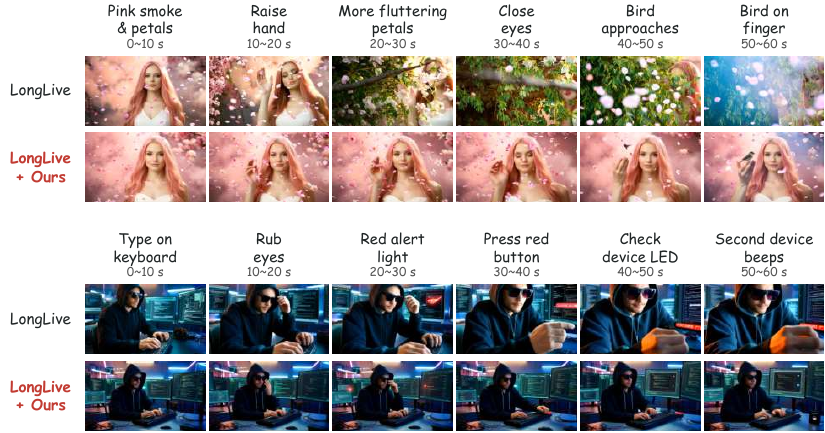}
 \caption{Multi-prompt generation with LongLive.}
 \label{fig:multi-prompt}
\end{figure}

We also evaluate 60-second multi-prompt video generation on LongLive \citep{yang2025longlive} using its official multi-prompt benchmark and training configuration, where the text prompt changes over the course of a long rollout.
As shown in Table~\ref{tab:multi-prompt}, \ours{} improves every evaluated dimension over the LongLive baseline---lifting AQ from 0.579 to 0.618, IQ from 0.698 to 0.716, SC from 0.968 to 0.978, and DD substantially from 0.472 to 0.628, while matching TF at 0.991.
Qualitatively, Fig.~\ref{fig:multi-prompt} illustrates that regularizing historical conditioning prevents the generator from being overly anchored to earlier frames, enabling smoother and more responsive transitions to new instructions (such as closing the eyes, a bird perching on a finger, or pressing a red button) while preserving subject identity.

\begin{table}[!htbp]
 \centering
 \renewcommand{\arraystretch}{1.12}
 \caption{VBench scores for 60s multi-prompt generation with LongLive.}
 \label{tab:multi-prompt}
 \vspace{4pt}
 \small
 \setlength{\tabcolsep}{3pt}
 \begin{tabular*}{\linewidth}{@{\extracolsep{\fill}}lrrrrrrr@{}}
  \toprule
  Method & AQ$\uparrow$ & BC$\uparrow$ & DD$\uparrow$ & IQ$\uparrow$ & MS$\uparrow$ & SC$\uparrow$ & TF$\uparrow$ \\
  \midrule
  LongLive & 0.579 & 0.957 & 0.472 & 0.698 & 0.980 & 0.968 & \textbf{0.991} \\
  LongLive + Ours & \textbf{0.618} & \textbf{0.965} & \textbf{0.628} & \textbf{0.716} & \textbf{0.986} & \textbf{0.978} & \textbf{0.991} \\
  \bottomrule
 \end{tabular*}
\end{table}

\FloatBarrier
\subsection{Text--Video Alignment}
\label{app:text-video-alignment}

To verify that reducing reliance on historical context does not weaken prompt adherence, Table~\ref{tab:overall-consistency} reports VBench Overall Consistency (OC, measured by ViCLIP text--video similarity) on 60s (326 prompts) and 240s (128 prompts) videos.
\ours{} consistently improves text--video alignment across all three backbones and both horizons (e.g., increasing 240s OC from 0.211 to 0.223 on Self Forcing, from 0.191 to 0.225 on Causal Forcing, and from 0.210 to 0.237 on LongLive). By curbing error accumulation and preventing the model from drifting away from the prompt over long rollouts, \ours{} keeps generated content more faithful to the text description.

\begin{table}[!htbp]
 \centering
 \renewcommand{\arraystretch}{1.12}
 \caption{Overall Consistency (text--video alignment) on 60s and 240s videos.}
 \label{tab:overall-consistency}
 \vspace{4pt}
 \small
 \setlength{\tabcolsep}{6pt}
 \begin{tabular*}{\linewidth}{@{\extracolsep{\fill}}llrr@{}}
  \toprule
  Backbone & Method & 60s OC$\uparrow$ & 240s OC$\uparrow$ \\
  \midrule
  \multirow{2}{*}{Self Forcing} & Baseline & 0.190 & 0.211 \\
   & Baseline + Ours & \textbf{0.197} & \textbf{0.223} \\
  \midrule
  \multirow{2}{*}{Causal Forcing} & Baseline & 0.177 & 0.191 \\
   & Baseline + Ours & \textbf{0.192} & \textbf{0.225} \\
  \midrule
  \multirow{2}{*}{LongLive} & Baseline & 0.184 & 0.210 \\
   & Baseline + Ours & \textbf{0.206} & \textbf{0.237} \\
  \bottomrule
 \end{tabular*}
\end{table}

\FloatBarrier
\section{Additional Qualitative Comparisons}
\label{app:qualitative}

\begin{figure}[!htbp]
 \centering
 \includegraphics[width=0.98\linewidth,height=0.73\textheight,keepaspectratio]{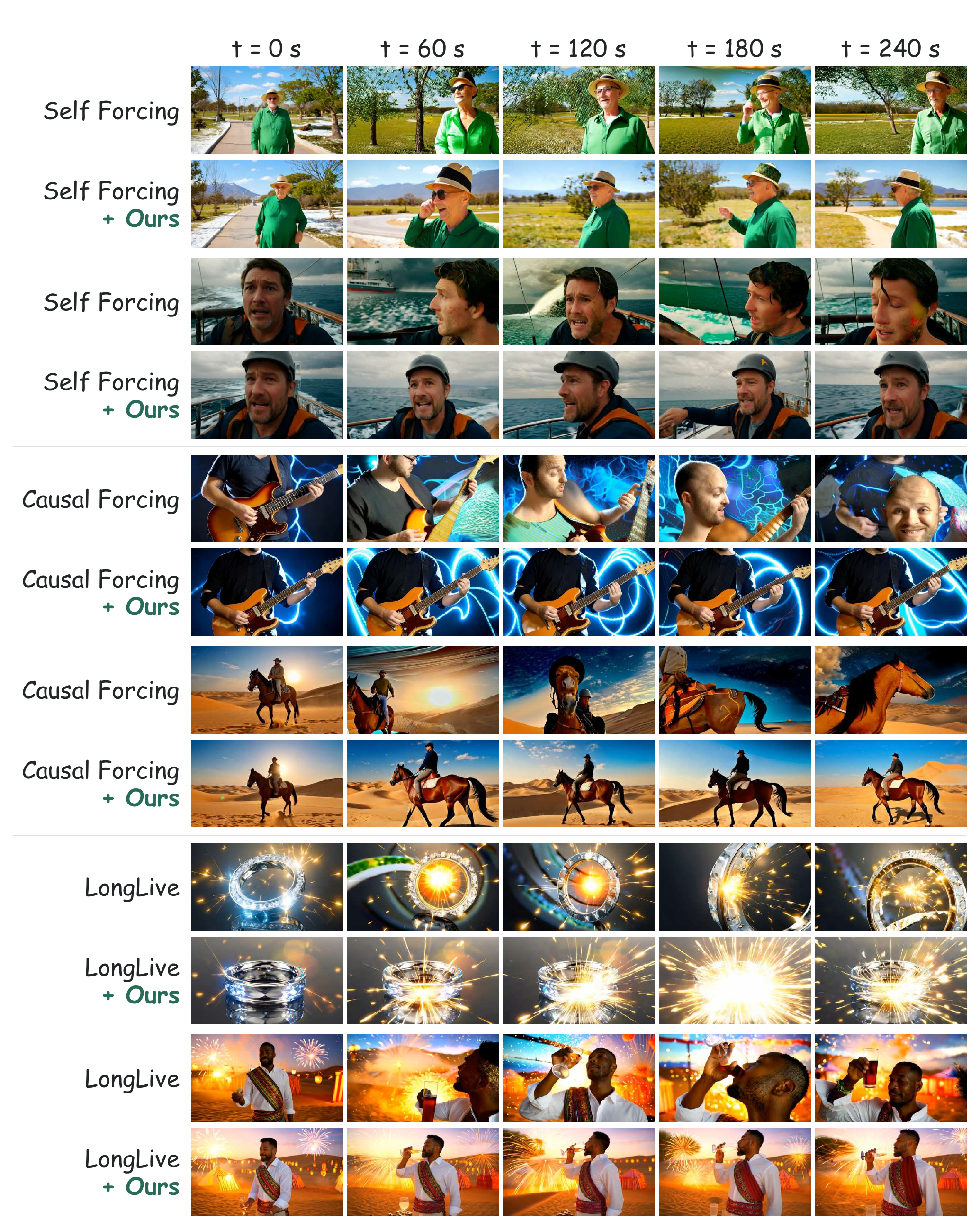}
 \caption{Additional baseline/\ours{} comparisons at timestamps
 0, 60, 120, 180, and 240 seconds.}
 \label{fig:supp-results}
\end{figure}

Fig.~\ref{fig:supp-results} provides two additional four-minute qualitative comparisons per baseline family, showing sampled frames at 0, 60, 120, 180, and 240 seconds. Across Self Forcing, Causal Forcing, and LongLive, the baselines progressively exhibit color shift, texture blurring, or structural drift over the four-minute horizon, whereas \ours{} preserves sharper visual details, cleaner backgrounds, and consistent subject appearance.

\FloatBarrier
\subsection{Uniform vs.\ \texorpdfstring{Top-$k$}{Top-k} Token Selection at Inference}
\label{app:topk-selection}
\begin{figure}[!htbp]
 \centering
 \includegraphics[width=\linewidth]{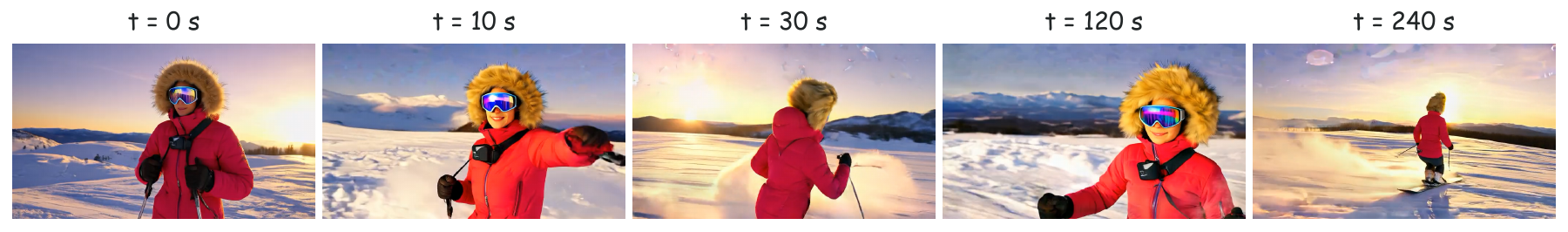}
 \caption{Inference-time top-$k$ token selection in \ours{}.}
 \label{fig:topk-selection}
\end{figure}

At inference, a natural alternative to random KV dropping is deterministic top-$k$ attention selection, which retains only the historical tokens with the highest attention scores while leaving the \ours{}-trained model unchanged. As shown in Fig.~\ref{fig:topk-selection}, however, replacing random KV dropping with deterministic top-$k$ selection introduces noticeable visual artifacts over long rollouts. Because autoregressive generation tends to assign high attention weights to prominent historical features, deterministic top-$k$ selection repeatedly attends to the same subset of tokens across consecutive steps and locks in accumulated errors, whereas random KV dropping breaks this feedback loop.

\end{document}